\documentclass[11pt,a4paper]{article}

\usepackage[T1]{fontenc}
\usepackage{lmodern}
\usepackage[english]{babel}
\usepackage[margin=0.78in]{geometry}
\usepackage{amsmath,amssymb}
\usepackage{booktabs,multirow,colortbl,longtable}
\usepackage{graphicx}
\usepackage{subcaption}
\usepackage{float}
\usepackage{microtype}
\usepackage[numbers,sort&compress]{natbib}
\usepackage[colorlinks=true,citecolor=blue,linkcolor=blue,urlcolor=blue]{hyperref}

\makeatletter
\let\inputtablerows\@@input
\makeatother

\title{QUILT: Quantum Observable Encoded Static Biases for Pruned MoE Recovery}
\author{%
Jialiang Tang\textsuperscript{1,2,3} \quad
Yuan Wei\textsuperscript{1} \quad
Longshan Xu\textsuperscript{1,4} \\[0.3em]
Junyue Ming\textsuperscript{1,2,3} \quad
Xiaohan Shan\textsuperscript{1}\quad
Xiaoming Sun\textsuperscript{2,3}\\[0.7em]
\parbox{0.96\textwidth}{\centering\small
\textsuperscript{1}\,Beijing Zhongke Liangshu Technology Co., Ltd., Beijing, China\\
\textsuperscript{2}\,State Key Lab of Processors, Institute of Computing Technology, Chinese Academy of Sciences, Beijing 100190, China\\
\textsuperscript{3}\,School of Computer Science and Technology, University of Chinese Academy of Sciences, Beijing 100049, China\\
\textsuperscript{4}\,School of Computer Science and Technology, East China Normal University, Shanghai 200062, China}}
\date{}

\begin{document}
\maketitle

\begin{abstract}
Sparse mixture-of-experts (MoE) models activate only a small subset of experts per token but still incurring the full memory overhead of the full expert pool. Static biases provide compact replacements for pruned experts, yet independently optimized biases do not explicitly share recovery parameters across experts. We present \textsc{QUILT}, a recovery framework that replaces each pruned expert with a static bias, learned by parameterized quantum circuits (PQCs) which supply low-weight Pauli expectations. 
Through \emph{observable encoding}, a classical encoder maps each expert's mean calibration output to coefficients that combine these expectations into an expert-specific readout. Further, experts with similar mean directions share a projection from their readouts back into the model's hidden space. On GLM-4.7-Flash, retaining 24 or 32 of 64 experts per layer yields six-task mean accuracies of 58.36\% and 62.87\%, respectively. Our method improves the six-task mean accuracy over direct biases by 0.89\% and 1.33\% at the two pruning levels. It also exceeds STEP, REAP, and MAN recovery protocols, with gains of 2.93\% and 1.52\% over the best of these baselines. 
On Moonlight-16B-A3B-Instruct, it exceeds the strongest evaluated native pruning baseline by 6.45 and 3.56 percentage points at the corresponding pruning levels. For GLM with 24 retained experts per layer, packed expert weights reduce peak A100 80GB GPU memory usage by 50.7\% compared with the unpruned model, while end-to-end throughput rises by 46.5\% under 16 concurrent requests with 512-token inputs and 128-token autoregressive generations. The code for QUILT is available at \href{https://github.com/JialiangTang/QUILT}{https://github.com/JialiangTang/QUILT}.

\end{abstract}

\section{Introduction}

As language models increase in scale, keeping their weights resident increases deployment memory requirements, while weight movement can limit inference throughput. Model compression is therefore important for practical deployment. In mixture-of-experts (MoE) models, routed-expert feed-forward networks (FFNs) account for a large share of the parameters. In GLM-5.3, for example, these FFNs make up approximately 97\% of the reported model size, even though each token activates only eight of the 256 routed experts in each MoE layer \citep{zai2026glm53}. Inference still requires storing all 256 expert networks alongside the layer’s shared expert. Pruning routed experts is therefore a natural way to reduce the model’s memory footprint. However, removing an expert also removes its weighted contribution to the layer output for every token that would have selected it.

To approximate the missing contribution, STEP replaces each pruned expert’s FFN with a trainable bias vector initialized to the expert’s mean output on calibration tokens \citep{zong2026step}. When the router selects a pruned expert’s original slot, the layer adds the corresponding bias to its output, scaled by the routing weight. However, directly optimizing each expert's static bias provides no structured generator for learning richer corrections during recovery. Rather, we investigate a structured parameterization based on PQCs, which induces shared features across experts and may facilitate recovery under limited calibration data.

On the other hand, a static bias must serve every token that selects its slot. When biases are trained independently, each bias receives a direct gradient only from tokens routed to its expert. An infrequently selected expert therefore supplies few examples for learning its own correction. This raises a question: can examples routed to one expert help train another expert's bias?

Expert merging suggests a way to share that signal. M-SMoE uses similarities in routing behavior to identify experts whose weights can be merged \citep{li2024merge}. For bias recovery, we assume that experts whose mean calibration outputs point in similar directions can share a projection during training. In this way, giving each expert's own input to shared projection lets the group pool gradients while maintaining a distinct bias for each slot.

Building on these two ideas, we introduce \textsc{QUILT} (\textbf{Qu}antum Observable Encod\textbf{i}ng to \textbf{L}earn S\textbf{t}atic Biases for Grouped Experts), which combines \emph{observable encoding} in PQCs with \emph{grouping of pruned experts} (see Figure~\ref{fig:combined}).
A PQC prepares one trainable state per MoE layer. For each removed expert, a classical encoder maps its mean calibration output to coefficients over low-weight Pauli operators. Each expert thus defines its own observables and obtains a distinct readout from the same set of Pauli expectation values. We group experts by the cosine similarity of their calibration means and use one projection per group to map these readouts into the model's hidden space. A training update to the projection can therefore refine several related experts' corrections. After training, we store one bias per removed expert and use it directly in the original routing path.

Our contributions are as follows.
\begin{enumerate}
  \item We introduce a PQC recovery architecture that combines expert-conditioned observables on a layer-shared quantum state with group-shared projections. It preserves an individual readout for each pruned expert while allowing related experts to train a common projection. Its observable encoding over a fixed bank of low-weight Pauli operators is compatible with classical shadow estimation, whose measurement count depends only logarithmically on the number of operators (see Appendix~\ref{app:pauli-shadows}).
  \item We develop a mean-anchored residual parameterization for shared bias generators, ensuring that all recovery methods start from the same calibration means while learning expert-specific corrections through structured parameter sharing. Each removed expert's replacement bias is the sum of its mean calibration output and a trainable offset, which is zero at initialization. The shared generator and direct-bias control thus begin with the same bias for each expert and learn their respective offsets through the language-model loss.
  \item We evaluate recovery on GLM-4.7-Flash and Moonlight-16B-A3B-Instruct with 24 or 32 of 64 routed experts retained per MoE layer. On GLM, with the same pruning mask and joint router updates, \textsc{QUILT} raises mean accuracy across six downstream tasks from 57.47\% to 58.36\% and from 61.54\% to 62.87\% respectively, compared to direct-bias recovery. On Moonlight, the corresponding mean accuracies are 53.03\% and 58.86\%, exceeding the strongest baseline at each pruning level. We also evaluate perplexity and, on GLM, serving memory and end-to-end output throughput. Peak memory falls by 50.7\% and 40.7\% at the two pruning levels, while end-to-end output throughput rises by 46.5\% and 37.1\% respectively.
\end{enumerate}

\section{Related Work}

\subsection{Expert pruning and merging}

Sparse MoE layers route each token to a subset of the available feed-forward experts \citep{shazeer2017moe}. Pruning reduces the number of expert networks be stored. Lu et al.\ study both expert removal and input-dependent skipping \citep{lu2024experts}. EEP searches for compressed expert configurations using an evolutionary algorithm \citep{liu2024eep}, and DiEP learns layer-specific pruning rates through differentiable expert selection \citep{bai2025diep}. Calibration-based methods obtain a mask by scoring individual experts. REAP accounts for the router weight and the magnitude of the expert output when estimating its contribution to the layer \citep{lasby2025reap}.

Expert merging also removes full networks, but uses the relationship between experts to decide which weights to combine. M-SMoE groups experts using routing statistics, aligns their neurons, and merges the aligned weights using activation frequencies \citep{li2024merge}. HC-SMoE builds a hierarchy from expert outputs so that experts with similar responses can be merged without retraining \citep{chen2025hcsmoe}. A related approach, $D^2$-MoE, decomposes expert weights into a shared base and an expert-specific residual, then compresses the residual by low-rank approximation \citep{gu2025d2moe}. These approaches suggest two design choices for recovery. We use similarity between calibration outputs to group removed experts, and share within each group only the projection that generates corrections. Each expert keeps its own calibration mean and replacement vector.

\subsection{Recovery for removed expert outputs}

A pruning mask specifies which weights survive. For a token previously routed to a removed expert, the resulting layer output also depends on how the model handles that router slot. Experiments with a fixed mask show that even rescaling the surviving router weights can change the relative performance of replacement methods \citep{ali2026replacement}. One way to preserve a contribution at low cost is to estimate its typical output from calibration data. FLAP uses activation statistics to construct compensating biases for pruned channels in dense language models \citep{an2024flap}. At the expert level, MoNE uses access frequency and output variance to identify experts whose outputs can be approximated by lightweight replacements \citep{zhang2026mone}.

STEP combines loss-aware calibration-token selection with post-pruning recovery. It initializes each removed expert's bias at its mean output on selected tokens routed to that expert, then refines the biases by fine-tuning \citep{zong2026step}. This work motivates learning to optimize the replacement bias vectors.

\subsection{Quantum readouts and parameter generation}

Parameterized quantum circuits (PQCs) can be optimized through expectation values of measured observables \citep{mitarai2018qcl}. For specific function-approximation and generative tasks, PQCs have been shown to offer greater expressive power or efficiency than classical neural networks \citep{du2020expressive,tang2026saqnn,abbas2021power}. Quantum-Train combines a quantum network with a classical map to generate neural-network weights \citep{liu2024quantumtrain}. Quantum Parameter Adaptation (QPA) applies this principle to language-model fine-tuning and exports the generated parameters for classical inference \citep{liu2025qpa}.

The choice of observable determines how a quantum state is read out. Molteni et al.\ fit the coefficients of a linear combination of Pauli operators using their expectation values on different input states \citep{molteni2026observables}. Classical shadows estimate quantum-state observables from randomized Pauli measurements \citep{huang2020shadows}. Our fixed bank of low-weight Pauli operators is compatible with this technique. Appendix~\ref{app:pauli-shadows} gives the complexity bound and its implications for the expert readouts. Pauli measurements and classical shadows have been widely used in quantum machine-learning tasks, including VSQL's classification using shadow features of quantum data \citep{li2021vsql} and Huang et al.'s use of classical shadows to learn ground-state properties of many-body systems and classify quantum phases \citep{huang2022manybody}.

\section{Bias Recovery with Quantum Observable Encoding}
\label{sec:method}

\subsection{Static replacement in the routed mixture}
\label{sec:problem}

Consider an MoE layer $l$ with hidden width $H$ and expert set $\mathcal E_l$. For a token representation $h$, the original router assigns weight $p_{l,e}(h)$ to expert $e$, with zero weight outside the selected set. The expert contribution to the layer is $f_l^{\mathrm{orig}}(h)=\sum_{e\in\mathcal E_l}p_{l,e}(h)F_{l,e}(h)$, where $F_{l,e}$ is the expert's feed-forward network (FFN). Given a fixed pruning mask, let $\mathcal K_l$ and $\mathcal R_l$ denote the retained and removed experts. Following the static replacement scheme of STEP \citep{zong2026step}, we preserve each expert's router slot and replace each removed FFN with a vector $b_{l,e}\in\mathbb R^H$. The recovered layer computes

\begin{equation}
 f_l(h)=\sum_{e\in\mathcal K_l}p_{l,e}(h)F_{l,e}(h)
       +\sum_{e\in\mathcal R_l}p_{l,e}(h)b_{l,e}.
 \label{eq:replacement-layer}
\end{equation}

Each selected retained expert still computes a token-specific output. For a removed expert, all tokens selecting its slot retrieve the same vector, scaled by their respective router weights. The learning problem is to choose these static vectors so that the pruned model predicts subsequent tokens accurately. Throughout recovery, $p_{l,e}$ denotes the current router, which can be frozen or jointly trained (Section~\ref{sec:train-export}).

\begin{figure}[tbp]
 \centering
 \includegraphics[width=\linewidth]{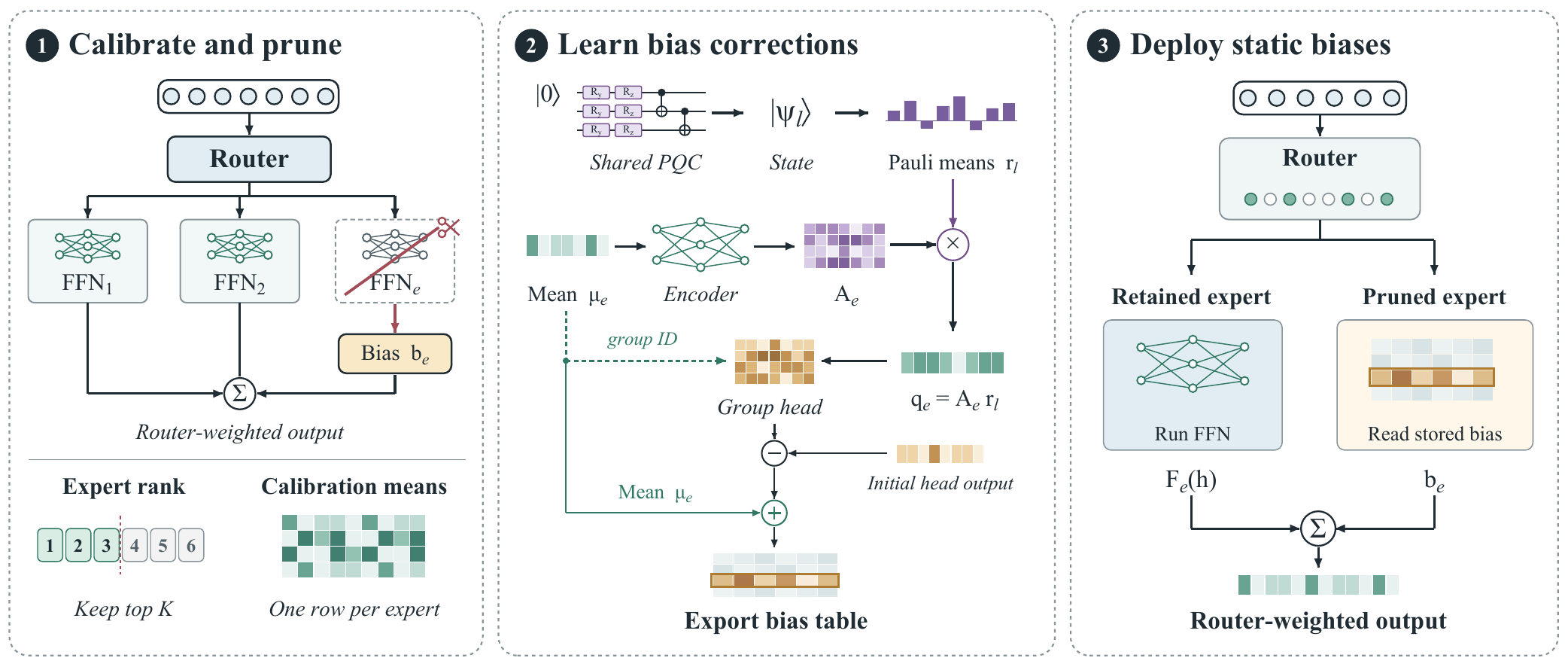}
 \caption{Recovery and deployment. Calibration determines the retained FFNs and the mean output of each removed expert. Recovery fits a correction to each mean. At inference each selected expert ID points to a retained FFN or an entry in the exported bias table.}
 \label{fig:framework}
\end{figure}

Figure~\ref{fig:framework} summarizes the workflow. We first select the experts to retain by calibration; the scoring rule is specified in the experimental setup. In a separate pass through the unpruned model we collect the positions $\mathcal T^\mu_{l,e}$ routed to each removed expert and average its FFN outputs before router weighting,

\begin{equation}
 \mu_{l,e}=\frac{1}{|\mathcal T_{l,e}^{\mu}|}
     \sum_{t\in\mathcal T_{l,e}^{\mu}}F_{l,e}(h_{l,t}),
 \qquad e\in\mathcal R_l .
 \label{eq:expert-mean}
\end{equation}

An expert with no calibration tokens receives the zero vector. The means remain fixed after calibration.

Let $\Theta$ denote the offline generator parameters, $\Theta_0$ their initial values, and $z_{l,e}(\Theta)$ the generator's candidate output for removed expert $e$ in layer $l$. The bias exported in Figure~\ref{fig:framework} is anchored at that expert's mean:
\begin{equation}
 b_{l,e}(\Theta)=\mu_{l,e}+z_{l,e}(\Theta)-z_{l,e}(\Theta_0).
 \label{eq:mean-anchor}
\end{equation}
Thus $b_{l,e}(\Theta_0)=\mu_{l,e}$. Section~\ref{sec:observable} constructs $z_{l,e}$ from a shared quantum state, expert-conditioned readouts, and group projections; Section~\ref{sec:offset} explains how the initial output is subtracted and the offset learned. Recovery updates the generator with next-token prediction loss. At deployment the router retrieves the learned $b_{l,e}$ by expert ID.

\subsection{Expert observable encoding and group-shared projections}
\label{sec:observable}

\begin{figure}[tbp]
 \centering
 \includegraphics[width=\linewidth]{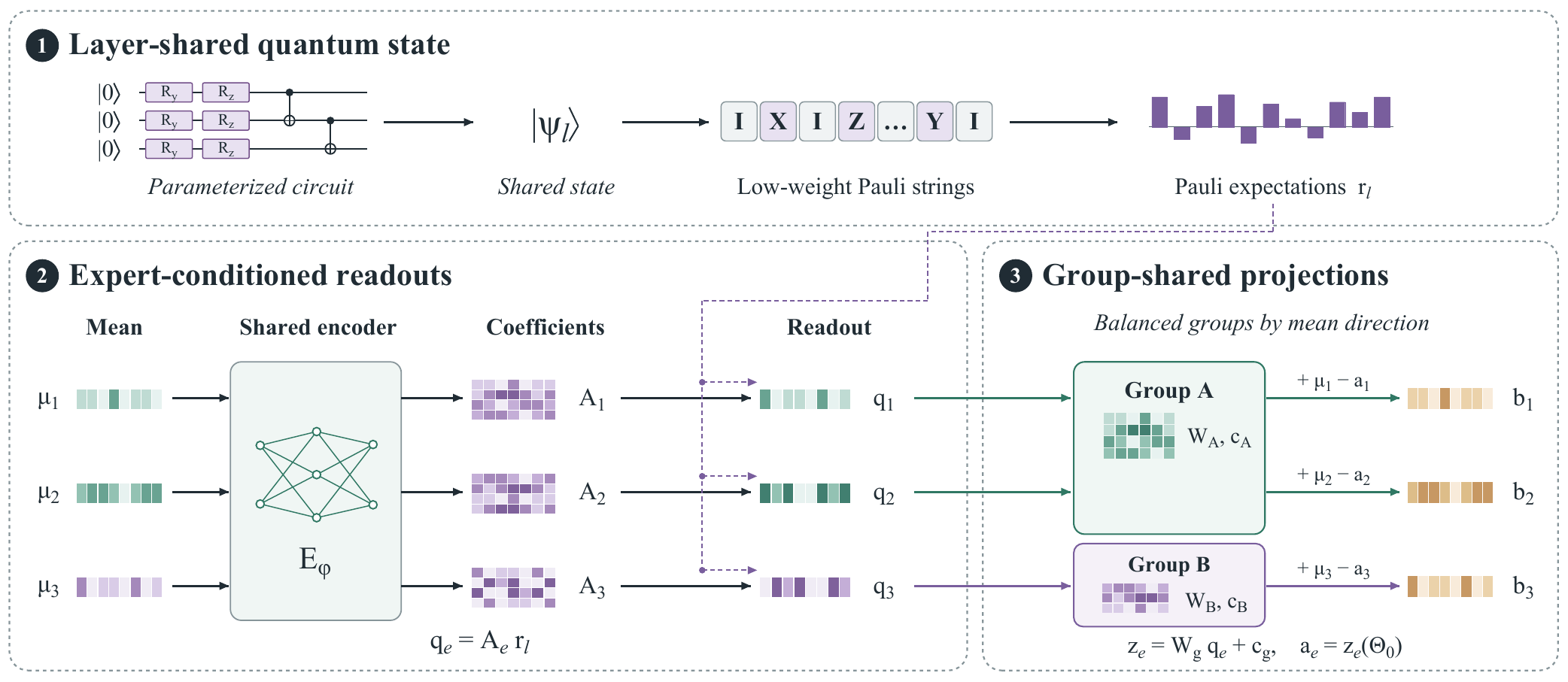}
 \caption{Combined generator. A layer-shared circuit supplies Pauli expectations $r_l$. The expert mean determines both the coefficient matrix $A_{l,e}$ and the group index $g_l(e)$. The selected affine head maps the readout $A_{l,e}r_l$ to hidden space.}
 \label{fig:combined}
\end{figure}

Equation~\eqref{eq:mean-anchor} expresses the recovery bias through a candidate output $z_{l,e}$. This section constructs that output (Figure~\ref{fig:combined}): a layer-shared circuit supplies Pauli expectations, while each expert's mean determines both which combinations are read and which group projection receives them.

\paragraph{Shared state and expert observables.}
An $n$-qubit PQC prepares $|\psi_l\rangle=U_l(\theta_l)|0\rangle^{\otimes n}$. We fix an ordered bank $\{P_j\}_{j=1}^M$ of nonidentity Pauli strings of weight at most $w$, where weight counts the nonidentity factors. There are $M=\sum_{s=1}^{w}\binom ns 3^s$ such strings. For the current circuit parameters we compute one vector of expectations for the entire layer, $r_{l,j}=\langle\psi_l|P_j|\psi_l\rangle$.

To specify which combinations each expert reads, a layer-shared encoder takes $\mu_{l,e}$ divided by a fixed layer-level root-mean-square scale and returns $D_{l,e}\in\mathbb R^{d\times R}$, where $d$ is the number of readout channels and $R$ is the latent width. A trainable layer-level matrix $C_l\in\mathbb R^{R\times M}$ expands these coefficients over the Pauli bank. With elementwise $\tanh$ and a stabilizer $\varepsilon_0>0$, the coefficient matrix $A_{l,e}\in\mathbb R^{d\times M}$ is

\begin{equation}
 T_{l,e}=\tanh(D_{l,e}C_l),\qquad
 A_{l,e,k,:}=\frac{T_{l,e,k,:}}{\max(\|T_{l,e,k,:}\|_2,\varepsilon_0)} .
 \label{eq:obs-coefficients}
\end{equation}

Row $k$ defines a Hermitian observable $O_{l,e,k}$. Linearity of expectation yields all $d$ expert readout channels by a classical matrix-vector product,

\begin{equation}
 O_{l,e,k}=\sum_{j=1}^{M}A_{l,e,k,j}P_j,\qquad
 q_{l,e,k}=\langle\psi_l|O_{l,e,k}|\psi_l\rangle
          =\sum_{j=1}^{M}A_{l,e,k,j}r_{l,j}.
 \label{eq:obs-readout}
\end{equation}

Equation~\eqref{eq:obs-readout} shows that all expert readouts in a layer depend on the same Pauli expectation vector $r_l$. On quantum hardware, local Pauli classical shadows \citep{huang2020shadows} can estimate all $M$ entries of $r_l$ from a single set of randomized measurements on copies of the current layer state. For a fixed maximum Pauli weight $w$ and confidence level, the number
of measurements sufficient to estimate all $M$ expectations to within a prescribed additive error $\eta$ grows only logarithmically with $M$. Given the resulting estimate $\widehat r_l$, each removed expert computes all its readout channels as $\widehat q_{l,e}=A_{l,e}\widehat r_l$ by classical matrix multiplication, without additional quantum measurements.
If every Pauli expectation is estimated to within $\eta$, the error in channel $k$ of expert $e$ satisfies
\begin{equation}
 \bigl|\widehat q_{l,e,k}-q_{l,e,k}\bigr|
 \leq \eta\,\bigl\|A_{l,e,k,:}\bigr\|_1 .
 \label{eq:shared-readout-error}
\end{equation}
Thus a single bound on the shared expectations applies to every expert, with each channel's sensitivity determined by the $\ell_1$ norm of its coefficient row. Appendix~\ref{app:pauli-shadows} derives the number of measurements sufficient to attain this precision at a given confidence level.

\paragraph{Grouping and shared projection.}
Within layer $l$, we partition the $R_l=|\mathcal R_l|$ removed experts into $G$ groups. We normalize each nonzero mean to unit length and compare the resulting vectors by their inner products. Farthest-point initialization with a fixed seed selects group prototypes. We assign expert--prototype pairs in descending similarity subject to group capacities, update each prototype from the mean of its members, and repeat until assignments stabilize or the iteration limit is reached. Each group contains $\lfloor R_l/G\rfloor$ or $\lceil R_l/G\rceil$ experts. The assignment $g_l(e)$ remains fixed during recovery. Group $g$ has one affine projection $W_{l,g}\in\mathbb R^{H\times d}$ and $c_{l,g}\in\mathbb R^H$. Combining this projection with the expert readout gives the generator output

\begin{equation}
 z_{l,e}(\Theta)=W_{l,g_l(e)}A_{l,e}(\mu_{l,e})r_l(\theta_l)+c_{l,g_l(e)}.
 \label{eq:generator-output}
\end{equation}

Here $q_{l,e}=A_{l,e}(\mu_{l,e})r_l(\theta_l)$, so the same expression is $z_{l,e}=W_{l,g_l(e)}q_{l,e}+c_{l,g_l(e)}$. Equation~\eqref{eq:generator-output} specifies the candidate output used in Eq.~\eqref{eq:mean-anchor}.

Let $v_{l,e}=\nabla_{z_{l,e}}\mathcal L_{\mathrm{rec}}$ be the gradient reaching expert $e$ through the routed sum. The gradient of the group-shared projection matrix accumulates the members' contributions:

\begin{equation}
 \nabla_{W_{l,g}}\mathcal L_{\mathrm{rec}}
 =\sum_{e:g_l(e)=g}v_{l,e}q_{l,e}^{\mathsf T}.
 \label{eq:group-gradient-W}
\end{equation}
The gradient of the group bias is the sum of the members' gradients:
\begin{equation}
 \nabla_{c_{l,g}}\mathcal L_{\mathrm{rec}}
 =\sum_{e:g_l(e)=g}v_{l,e}.
 \label{eq:group-gradient-c}
\end{equation}

A token selecting one member can therefore change the projection later applied to another. Grouping reduces the number of trainable projection parameters per layer from $R_lH(d+1)$ for expert-specific heads to $GH(d+1)$.

\subsection{Mean initialization and offset learning}
\label{sec:offset}

Among constant replacements for an observed expert, the sample mean in Eq.~\eqref{eq:expert-mean} minimizes $\sum_{t\in\mathcal T^\mu_{l,e}}\allowbreak \|F_{l,e}(h_{l,t})-b\|_2^2$ over constant vectors $b$. STEP uses this unweighted least-squares solution to initialize an expert bias \citep{zong2026step}. We use this mean as the initial replacement output for each removed expert.

To implement Eq.~\eqref{eq:mean-anchor}, we set $c_{l,g}^{(0)}=0$, evaluate the generator once, and cache each expert's initial projection output $a_{l,e}=W_{l,g_l(e)}^{(0)}q_{l,e}^{(0)}$ as a constant. At initialization $z_{l,e}(\Theta_0)=a_{l,e}$, so the initial correction is zero. During training, $\mu_{l,e}$ and $a_{l,e}$ stay fixed. Gradients flow through the current $z_{l,e}(\Theta)$, allowing both the readout and the projection to learn from the first update.

\subsection{Recovery training and static deployment}
\label{sec:train-export}

After calibration, we minimize the token-averaged causal language-model loss over recovery sequences $x\in\mathcal D_{\mathrm{rec}}$. Let $N_{\mathrm{tok}}=\sum_{x\in\mathcal D_{\mathrm{rec}}}(|x|-1)$ denote the number of target positions and $\Omega$ the parameters updated in the run. The objective is

\begin{equation}
 \mathcal L_{\mathrm{rec}}(\Omega)=-\frac{1}{N_{\mathrm{tok}}}
  \sum_{x\in\mathcal D_{\mathrm{rec}}}\sum_{t=2}^{|x|}
  \log P_\Omega(x_t\mid x_{<t}).
 \label{eq:recovery-loss}
\end{equation}

For the combined method, gradients through Eq.~\eqref{eq:replacement-layer} update the circuit angles, observable encoder, coefficient matrix, and group projections. With a frozen router (w/o router updates), these constitute all trainable parameters. With joint router updates (w/ router updates), $\Omega$ also includes the router parameters, so token assignments and weights can change while expert IDs and the pruning mask remain fixed. The retained FFNs and the rest of the backbone stay frozen in both settings.

We select a checkpoint using held-out monitoring loss (Section~\ref{sec:experiments}), evaluate Eq.~\eqref{eq:mean-anchor} once per removed expert, and export the resulting vectors indexed by layer and expert ID. For each selected slot it either evaluates the retained FFN or looks up the exported bias, then applies the router weight in Eq.~\eqref{eq:replacement-layer}. This keeps the circuit and encoder offline and releases the memory occupied by the removed FFNs.

\section{Experiments and Analysis}
\label{sec:experiments}
\subsection{Experimental Setup}

\paragraph{Model and expert selection.}
We study GLM-4.7-Flash \citep{zai2026glm} and Moonlight-16B-A3B-Instruct. Both models have 64 routed experts per MoE layer. For each model, we evaluate two pruning levels, retaining $K\in\{24,32\}$ routed experts per layer.

For GLM-4.7-Flash, the 29.94B-parameter model has one dense layer and 46 MoE layers. Each token selects four routed experts and uses one shared expert. For the recovery comparisons, we record the calibration positions $\mathcal T_{l,e}$ sent to each expert by the unpruned model. Following MAN \citep{liu2026man}, we rank experts by the mean norm of their FFN outputs at those positions, before router weighting:
\begin{equation}
 s_{l,e}=\frac{1}{|\mathcal T_{l,e}|}\sum_{t\in\mathcal T_{l,e}}\|F_{l,e}(h_{l,t})\|_2 .
 \label{eq:expert-score}
\end{equation}
An expert without calibration observations receives a score of zero. We retain the $K$ highest-scoring routed experts in each MoE layer and use a separate calibration pass to estimate the output means in Eq.~\eqref{eq:expert-mean}.

For Moonlight-16B-A3B-Instruct, the approximately 16B-parameter model \citep{moonshot2025moonlight} has a dense first layer and 26 MoE layers. Each MoE layer has 64 routed experts, selects six per token, and includes two shared experts. We apply the same expert-scoring rule to Moonlight's own unpruned model and build its calibration cache with its own tokenizer. We retain $K$ routed experts per layer; the dense layer and shared experts remain intact. Its output means are estimated in a separate calibration pass.

\paragraph{Recovery method and primary comparison.}
Our full method uses one shared eight-qubit, two-layer RY/RZ--CNOT PQC per MoE layer on both GLM-4.7-Flash and Moonlight-16B-A3B-Instruct, computing the expectations of all $M=1788$ nonidentity Pauli strings of weight at most $w=3$. Both models have a hidden width of 2,048; the encoder maps each removed expert's 2,048-dimensional calibration mean through a 32-dimensional hidden layer to a $d\times16$ output ($d=8$). A trainable coefficient matrix $C_l\in\mathbb R^{16\times1788}$ expands this compact output into coefficients over the Pauli expectations, yielding an expert-specific readout. Experts with similar mean directions form $G=4$ groups and share a projection that turns their readouts into corrections to their respective calibration means. The generator uses a learning rate of $6\times10^{-5}$ and is jointly trained with the router for 4,096 recovery updates. The primary comparison includes the unpruned model, native STEP, REAP, and MAN pruning \citep{zong2026step,lasby2025reap,liu2026man}, and our full method. Table~\ref{tab:main} reports the primary results.

\paragraph{Ablation study design.}
On GLM-4.7-Flash, we conduct two groups of ablation experiments. The first group tests the contributions of the bias generator, expert observable encoding, and group-shared projections to recovery. We compare direct bias, grouped PQC, and observable PQC with the full method. Direct bias starts at the calibration mean and trains an independent $H$-dimensional replacement vector per removed expert, providing a reference without a generator. Grouped PQC keeps group-shared projections but replaces the shared circuit's expert-conditioned readout with per-expert circuit readouts. It gives each expert separate circuit angles $\theta_{l,e}$ and measures qubit $k$ after a fixed basis rotation $V$: $q_{l,e,k}=\langle 0|U_{l,e}^{\dagger}V^{\dagger}Z_kVU_{l,e}|0\rangle$, where $|0\rangle$ is the all-zero register. Observable PQC retains the expert-conditioned readout $q_{l,e}=A_{l,e}r_l$ but uses an independent affine projection per expert. We evaluate each of these four variants with either a frozen router (w/o router updates) or joint router updates (w/ router updates); replacing removed experts with their calibration means gives the pre-recovery reference. Table~\ref{tab:settings} lists circuit gates and learning rates for each variant. Table~\ref{tab:ablation} reports the first group's results.

The second group controls for the trainable readout parameter count and group capacities to test the roles of the circuit readout and mean-direction grouping. To compare the circuit readout with a classical readout of the same trainable size, the classical shared-readout control replaces the Pauli expectation vector with $r_l^{\mathrm{cl}}=\tanh(B_lu_l)$, where $u_l\in\mathbb R^{32}$ is trainable and $B_l\in\mathbb R^{1788\times32}$ is a fixed random matrix. The 32 trainable scalars match the angle count of the eight-qubit, two-layer RY/RZ circuit. We initialize $u_l$ away from zero and match the initial root-mean-square magnitude of the classical and circuit readouts.
To test whether grouping experts by the direction of their calibration means improves recovery, we compare it with random grouping at the same group sizes. The random-grouping control retains the shared PQC, observable encoder, and four group projections. Within each layer, we randomly shuffle the removed expert IDs and split the shuffled list into four groups of ten experts at $K=24$ or eight experts at $K=32$. These assignments remain fixed throughout recovery. The number and capacities of the projections are therefore unchanged, permitting a comparison of mean-direction grouping and random sharing relationships. Both controls use the same pruning mask and calibration means as the full method. After choosing their respective readout or group assignments, each caches its own initial projection output and computes the biases as in Eq.~\eqref{eq:mean-anchor}, so all start from the same mean-bias table. Both jointly update the router with a generator learning rate of $6\times10^{-5}$ and 4,096 recovery updates. Figure~\ref{fig:quantum-module-ablation} and Figure~\ref{fig:grouping-ablation} reports the second group's results.

\paragraph{Recovery training details.}
Our experiments compute each circuit's expectation vector $r_l$ and its gradients by exact state-vector simulation. If the offline generator runs on a quantum device, local Pauli classical shadows \citep{huang2020shadows} can estimate all $M$ expectations for a layer state from the same measurement records; Appendix~\ref{app:pauli-shadows} gives the measurement bound.
Within each model, our recovery method and its ablation controls use the same C4 calibration cache \citep{raffel2020t5}: 2,048 blocks of 2,048 tokens, visited for two epochs with batch size one, giving 4,096 AdamW updates. Computation uses BF16, weight decay $0.1$, and a fixed cache seed of 42. A disjoint C4 monitor of 1,024 documents is evaluated before training and every 512 updates; the checkpoint minimizing monitor loss is used for all held-out evaluations.

\begin{table}[tbp]
\centering
\footnotesize
\setlength{\tabcolsep}{3.5pt}
\begin{tabular}{lcccc}
\toprule
Recovery family & Learning rate & Circuit & Heads/layer & $w$ \\
\midrule
Direct bias & $3\times10^{-4}$ & --- & direct vectors & --- \\
Grouped PQC & $6\times10^{-5}$ & RX/RZ--CZ & $G=4$ & --- \\
Observable PQC & $3\times10^{-5}$ & RY/RZ--CZ & one/expert & 3 \\
Observable + grouped PQC & $6\times10^{-5}$ & RY/RZ--CNOT & $G=4$ & 3 \\
\bottomrule
\end{tabular}
\caption{Learning rates, circuit gates, and projection configurations for the GLM-4.7-Flash recovery variants. Each variant uses the same settings at $K=24,32$ with either a frozen or jointly updated router. PQC circuits have eight qubits, two layers, and $d=8$ readout channels. The observable encoder has widths $2048\rightarrow32\rightarrow d\times16$ and a trainable coefficient matrix $C_l\in\mathbb R^{16\times1788}$; for $n=8,w=3$, the number of low-weight nonidentity Pauli strings is $M=1788$.}
\label{tab:settings}
\end{table}

\paragraph{Evaluation.}
C4 and WikiText-2 \citep{raffel2020t5,merity2016wikitext} report perplexity from token-weighted next-token negative log-likelihood. C4 testing uses 2,048 held-out validation documents, separate from both training and monitoring; WikiText-2 uses its full 4,358-line test split. The evaluation pipeline concatenates documents with separators and segments them into 2,048-token sequences. PIQA validation (1,838 examples) \citep{bisk2020piqa}, BoolQ validation (3,270) \citep{clark2019boolq}, ARC-Challenge test (1,172) \citep{clark2018arc}, and HellaSwag validation (10,042) \citep{zellers2019hellaswag} use zero-shot candidate-continuation scoring. The selected answer has the highest unnormalized sum of continuation-token log probabilities; we report accuracy for each task.

C-Eval is evaluated on all 1,346 labeled validation questions with the official zero-shot prompt \citep{huang2023ceval}. We compare the scores of A, B, C, and D immediately following the answer prefix. MMLU \citep{hendrycks2020mmlu} uses its full 14,042-question test split across 57 subjects, with five development examples per subject and the same four-option scoring rule. Avg6 is the unweighted mean accuracy of PIQA, BoolQ, ARC-Challenge, HellaSwag, C-Eval, and MMLU.

\paragraph{Inference benchmark.}
We benchmark the unpruned model and the $K=24,32$ Direct (w/ router updates) and Obs+grouped PQC (w/ router updates) recoveries on one A100 80GB GPU with BF16 weights and tensor parallelism one. Each model runs in a separate process under vLLM \citep{kwon2023vllm}. For the pruned models, we adapt the MoE inference path to pack only retained experts into GPU-resident weights and substitute exported bias vectors for removed experts. This releases the pruned FFN weights from GPU memory.

We use vLLM with a 5 GiB KV cache and an 8,192-token batch budget. Identical synthetic English prompts have input/output lengths of $512/128$, $2048/256$, and $4096/512$ tokens, with greedy decoding, fixed output lengths, and concurrencies of 1, 4, and 16. Prefill uses segmented CUDA graphs and decode uses full CUDA graphs. Each workload is warmed up once and measured three times; we report the median. End-to-end output throughput divides the number of generated tokens by request submission-to-completion time, including prefill and decode. GPU memory is the sampled whole-card peak at approximately 0.2-second intervals.

\subsection{Performance Comparison after Expert Pruning}
\label{sec:results}

Table~\ref{tab:main} presents the main experimental results, comparing the models obtained by each pruning procedure on GLM-4.7-Flash and Moonlight-16B-A3B-Instruct.

\begin{table}[H]
\centering
\scriptsize
\setlength{\tabcolsep}{3pt}
\renewcommand{\arraystretch}{1.10}
\caption{Primary comparison on GLM-4.7-Flash and Moonlight-16B-A3B-Instruct. Native STEP, REAP, and MAN use their original pruning protocols; ours combines observable encoding and grouped projection with joint router updates. C4 and WT2 report perplexity. Avg6 is the mean of the six accuracy columns. Bold and underline indicate the best and second-best pruned models within each model and $K$.}
\label{tab:main}
\resizebox{\linewidth}{!}{%
\begin{tabular}{l|c|l|rr|rrrrrr|r}
\toprule
\textbf{Model} & \textbf{Experts} & \textbf{Method} & \textbf{C4} $\downarrow$ & \textbf{WT2} $\downarrow$ & \textbf{PIQA} $\uparrow$ & \textbf{BoolQ} $\uparrow$ & \textbf{ARC-C} $\uparrow$ & \textbf{HS} $\uparrow$ & \textbf{C-Eval} $\uparrow$ & \textbf{MMLU} $\uparrow$ & \textbf{Avg6} $\uparrow$ \\
\midrule
\inputtablerows tables/main_results.tex
\bottomrule
\end{tabular}}
\end{table}

On GLM-4.7-Flash, with 24 and 32 experts retained per layer, our method reaches six-task mean accuracies (Avg6) of 58.36\% and 62.87\%. MAN has the highest Avg6 among the three native baselines, at 55.43\% and 61.35\%, giving gains of 2.93 and 1.52 percentage points. At $K=32$, our method has the lowest perplexity on both C4 and WikiText-2 among the pruned GLM systems in Table~\ref{tab:main}. Relative to the unpruned GLM model, the full method at $K=32$ also reduces held-out C4 perplexity from 18.156 to 17.100.

On Moonlight-16B-A3B-Instruct, our method reaches Avg6 values of 53.03\% at $K=24$ and 58.86\% at $K=32$. The strongest native baseline is STEP at $K=24$ (46.58\%) and MAN at $K=32$ (55.30\%), giving our method gains of 6.45 and 3.56 percentage points, respectively.
Across both models and both pruning levels, our method achieves the highest six-task mean accuracy among the pruning methods evaluated. On both models, its lead over the strongest baseline is larger when only 24 of 64 experts are retained per layer.

\subsection{Ablation Analysis of Bias Recovery}

Table~\ref{tab:ablation} reports GLM-4.7-Flash recovery with a fixed pruning mask and calibration means at each $K$.

\begin{table}[H]
\centering
\scriptsize
\setlength{\tabcolsep}{3pt}
\renewcommand{\arraystretch}{1.10}
\caption{Recovery ablation on GLM-4.7-Flash with the same experts retained across methods. w/o denotes a frozen router; w/ denotes joint router updates. The mean-only group marks the starting point. Bold and underline indicate the best and second-best recovery results at each $K$, excluding the mean-only group. Metric definitions follow Table~\ref{tab:main}.}
\label{tab:ablation}
\resizebox{\linewidth}{!}{%
\begin{tabular}{c|l|rr|rrrrrr|r}
\toprule
\textbf{Experts} & \textbf{Recovery setting} & \textbf{C4} $\downarrow$ & \textbf{WT2} $\downarrow$ & \textbf{PIQA} $\uparrow$ & \textbf{BoolQ} $\uparrow$ & \textbf{ARC-C} $\uparrow$ & \textbf{HS} $\uparrow$ & \textbf{C-Eval} $\uparrow$ & \textbf{MMLU} $\uparrow$ & \textbf{Avg6} $\uparrow$ \\
\midrule
\inputtablerows tables/ablation_results.tex
\bottomrule
\end{tabular}}
\end{table}

\paragraph{Observable encoding and group-shared projections.}
The first ablation group tests the roles of the bias generator, expert observable encoding, group-shared projections, and router updates in recovery. Table~\ref{tab:ablation} shows that the full method with joint router updates achieves the highest Avg6 at both pruning levels: 58.36\% at $K=24$ and 62.87\% at $K=32$. It also exceeds both grouped PQC and observable PQC at each level. Under the same router policy and update budget, direct bias reaches 57.47\% and 61.54\% on Avg6, giving the full method gains of 0.89 and 1.33 percentage points. With a frozen router, the full method still scores 57.09\% and 62.56\% on Avg6, 2.04 and 0.25 points above direct bias under the same policy. At $K=24$, it leads on BoolQ (81.22\%) and C-Eval (42.20\%); at $K=32$, it leads on PIQA (78.29\%) and BoolQ (81.68\%) while attaining the lowest WikiText-2 perplexity (11.226). At $K=32$ with joint router updates, the full method reduces C4 perplexity from 17.205 to 17.100 and WikiText-2 perplexity from 11.427 to 11.226 relative to direct bias. It also raises C-Eval accuracy by 2.75 percentage points. These results not only show that our method achieves a clear gain over direct bias, but also support the effectiveness of observable encoding and the grouped PQC architecture in the full method.

\begin{figure}[tbp]
    \centering
    \includegraphics[width=\linewidth]{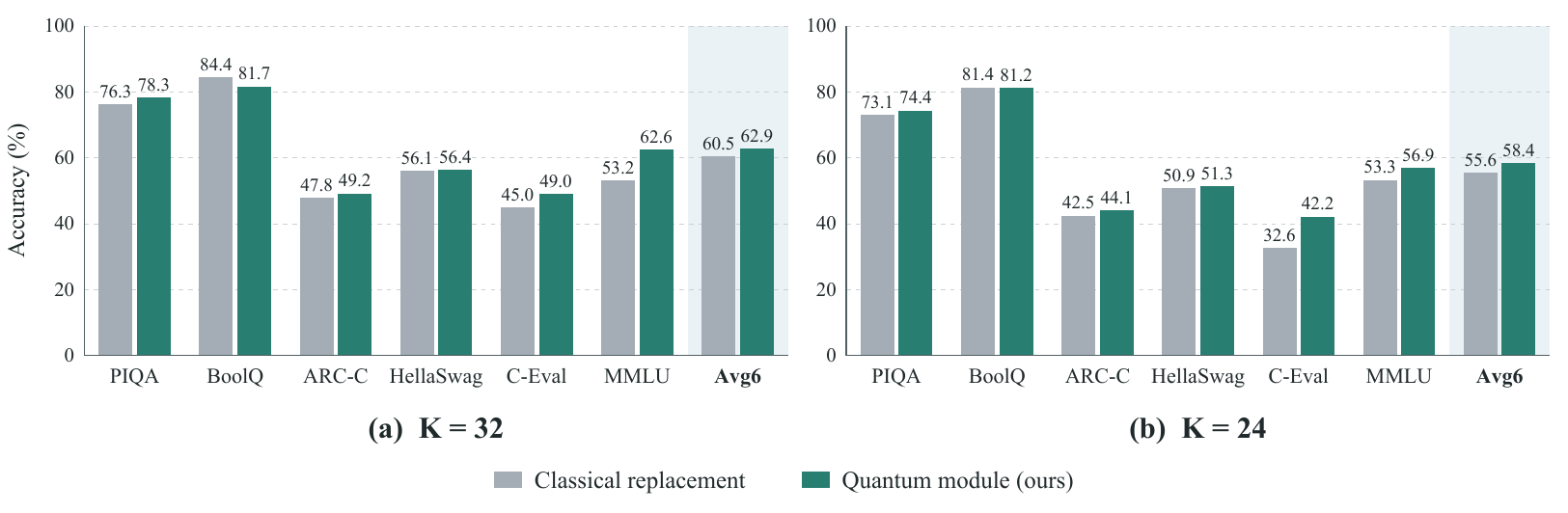}
    \caption{Quantum readout ablation on GLM-4.7-Flash. The classical shared
    readout and our PQC readout use the same observable encoder, four group
    projections, and 32 trainable readout parameters per layer. Both
    configurations jointly update the router. Panel (a) retains 32 experts
    per layer and panel (b) retains 24. Avg6 is the unweighted mean of the
    six task accuracies.}
    \label{fig:quantum-module-ablation}
\end{figure}

\begin{figure}[tbp]
    \centering
    \includegraphics[width=\linewidth]{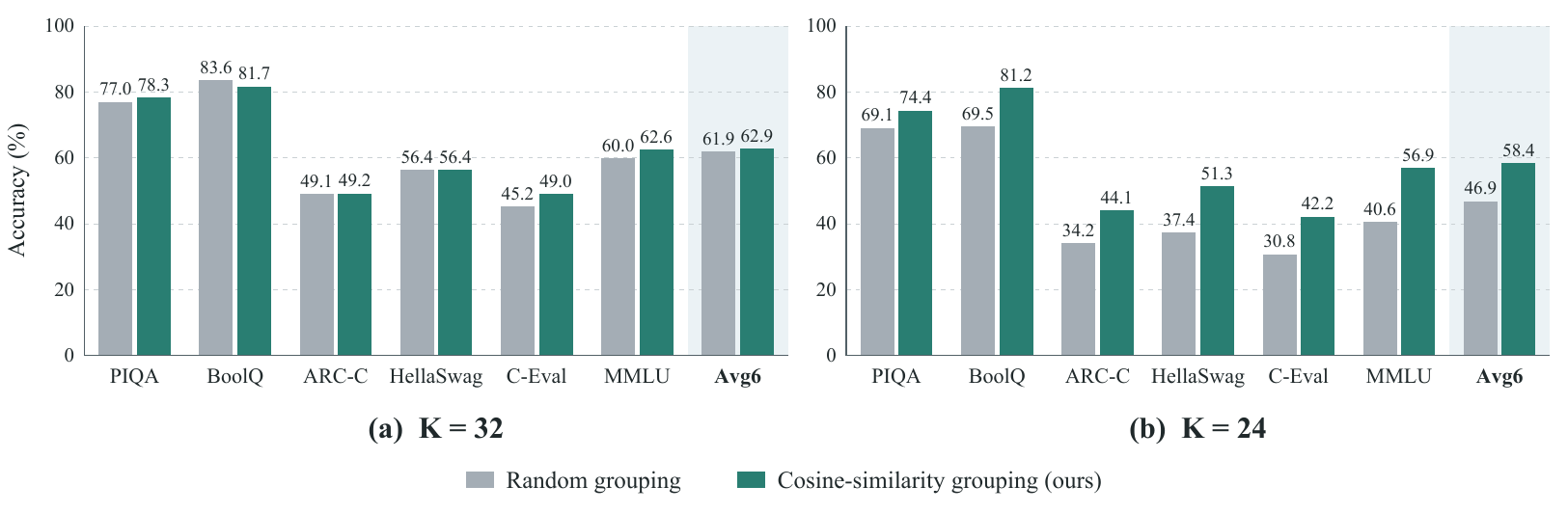}
    \caption{Grouping criterion ablation on GLM-4.7-Flash. We compare random
    equal-size grouping with grouping by the cosine similarity of expert
    mean directions. Both configurations use four group projections per
    layer with identical group capacities and jointly update the router.
    Panel (a) retains 32 experts per layer and panel (b) retains 24. Avg6
    is the unweighted mean of the six task accuracies.}
    \label{fig:grouping-ablation}
\end{figure}

\paragraph{Effect of the quantum readout.}
Figure~\ref{fig:quantum-module-ablation} compares the classical shared readout with the PQC readout. Both configurations use the same observable encoder and four group projections, with 32 trainable readout parameters per layer. The classical shared readout achieves Avg6 scores of 55.64\% at $K=24$ and 60.47\% at $K=32$. The complete PQC configuration scores 2.72 and 2.40 percentage points higher, respectively. At $K=24$, the PQC readout improves C-Eval accuracy by 9.58 percentage points (Figure~\ref{fig:quantum-module-ablation}(b)). At $K=32$, it improves MMLU accuracy by 9.47 percentage points (Figure~\ref{fig:quantum-module-ablation}(a)).
These results support the effectiveness of our quantum readout.

\paragraph{Effect of similarity-based expert grouping.}
Figure~\ref{fig:grouping-ablation} compares random equal-size grouping with grouping by the cosine similarity of expert mean directions. Both configurations use four projections per layer with identical group capacities. Random grouping achieves Avg6 scores of 46.93\% at $K=24$ and 61.87\% at $K=32$. Mean-direction grouping improves Avg6 at both pruning levels, with a larger gain at $K=24$ (11.43 percentage points) than at $K=32$ (1.00 percentage point). At $K=32$, mean-direction grouping also improves C-Eval and MMLU accuracy (Figure~\ref{fig:grouping-ablation}(a)). These results support the effectiveness of our mean-direction grouping criterion.

\subsection{Recovery cost and serving performance}

Table~\ref{tab:cost} reports parameter counts and offline training times. Times are measured on GLM-4.7-Flash with exact state-vector simulation, using the same 2,048 C4 blocks for two epochs. The trainable counts include the classical projection and encoder wherever they are used.

\begin{table}[H]
\centering
\footnotesize
\setlength{\tabcolsep}{3pt}
\begin{tabular}{@{}clrrr@{}}
\toprule
$K$ & Recovery family & Total B & \shortstack{Effective M\\w/o / w/} & \shortstack{Time (h:mm:ss)\\w/o / w/} \\
\midrule
24 & Direct bias & 12.585 & 3.768 / 9.798 & 1:16:30 / 1:15:12 \\
24 & Grouped PQC & 12.588 & 3.450 / 9.480 & 2:35:34 / 2:33:51 \\
24 & Obs PQC & 12.623 & 38.443 / 44.472 & 2:30:42 / 2:31:50 \\
24 & Obs+grouped PQC & 12.593 & 7.919 / 13.949 & 2:33:53 / 2:27:52 \\
\midrule
32 & Direct bias & 16.058 & 3.015 / 9.044 & 1:22:48 / 1:20:45 \\
32 & Grouped PQC & 16.061 & 3.439 / 9.468 & 2:40:43 / 2:40:53 \\
32 & Obs PQC & 16.090 & 31.660 / 37.689 & 2:40:23 / 2:40:41 \\
32 & Obs+grouped PQC & 16.066 & 7.919 / 13.949 & 2:45:12 / 2:42:12 \\
\bottomrule
\end{tabular}
\caption{Recovery training resources. Total parameters are rounded estimates of physically stored model parameters in billions. Effective trainable counts include only the removed-expert bias entries for Direct, all generator parameters for other families, and approximately 6.029 million additional parameters with router updates. Each pair lists the w/o and w/ router-update settings in that order. Training time covers 4,096 updates.}
\label{tab:cost}
\end{table}

At $K=32$ with a frozen router, using four group projections in the observable generator reduces the trainable count from 31.660 million with one projection per removed expert to 7.919 million, a reduction of about 75\%.

\begin{figure}[H]
\centering
\includegraphics[width=\linewidth]{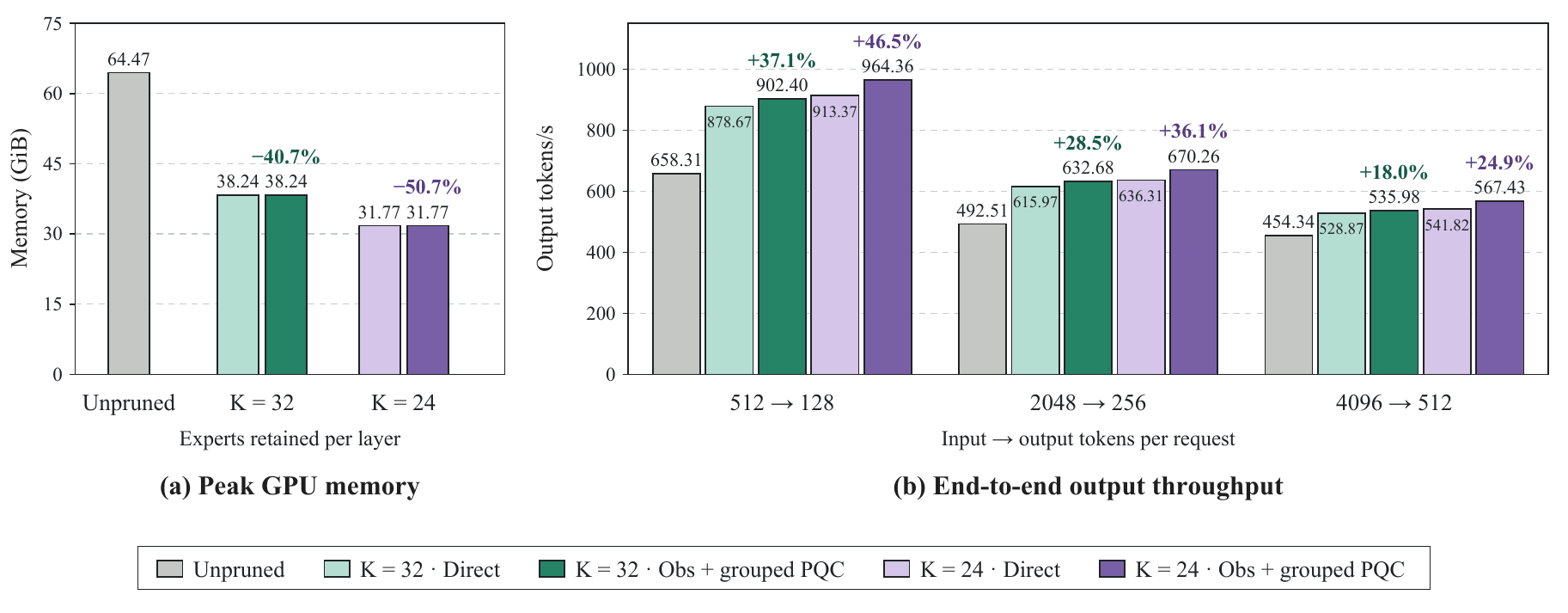}
\caption{Serving memory and throughput on one A100 80GB. Memory is the sampled whole-card peak. Throughput is the median of three runs at concurrency 16. Percentages show changes relative to the unpruned model.}
\label{fig:serving}
\end{figure}

After recovery, we export one static bias per removed expert and pack the retained FFNs for serving. Figure~\ref{fig:serving} reports measurements on one A100 80GB GPU for the unpruned model and both joint-router recoveries.

At a fixed $K$, both recovery methods reach the same sampled peak GPU memory. Packing the surviving experts reduces the peak from 64.47 GiB to 38.24 GiB at $K=32$ and 31.77 GiB at $K=24$, reductions of 40.7\% and 50.7\%. Both models use the exported vectors directly in the routed sum, so the bias generator adds no per-token circuit evaluation.

Throughput depends on the workload. With 512 input tokens and 128 output tokens per request, the $K=32$ combined model improves end-to-end output throughput over the unpruned model by 7.5\% at concurrency 1, 28.6\% at concurrency 4, and 37.1\% at concurrency 16. At concurrency 16 the $K=24$ model reaches 964.36 generated tokens/s, up 46.5\% from 658.31. Across all nine combinations of sequence length and concurrency, the measured gains range from 6.2\% to 37.1\% at $K=32$ and from 8.7\% to 46.5\% at $K=24$.

Comparing the two combined models on the same serving implementation gives the cost of pruning further. Keeping 24 experts per layer in place of 32 saves another 6.47 GiB and supplies about 62 additional output tokens/s on the $512\rightarrow128$ workload at concurrency 16. Over the same change in expert count, Avg6 falls from 62.87\% to 58.36\%.

Appendix~\ref{app:serving-detail} reports the complete per-workload latency and throughput measurements for all five serving configurations.

\section{Conclusion}

Pruning experts can reduce GPU memory usage and improve inference throughput in sparse MoE models, but removing an expert also discards its contribution to every token that would have selected it. We introduce \textsc{QUILT} to approximate these missing contributions with a learned static bias at each pruned expert's original router slot. We start each bias at the expert's mean calibration output and learn corrections jointly across related experts. Within each MoE layer, a parameterized quantum circuit prepares one shared state and supplies the expectation values of a fixed set of low-weight Pauli operators. A classical encoder maps each expert's calibration mean to coefficients that combine these expectations into an expert-specific readout. We group removed experts by the cosine similarity of their means and use one projection per group to map the readouts into the model's hidden space. A token routed to one expert can thus update the projection used by other group members, while each expert retains its own readout and bias. We cache the initial projection output for each expert and learn only the offset from its calibration mean. After training, each removed expert is represented by a single static vector. At inference, the model retrieves this vector by the original expert ID and weights it by the current token's routing weight.

On GLM-4.7-Flash, retaining 24 experts per layer yields a six-task mean accuracy of 58.36\%, exceeding STEP, REAP, and MAN by 8.96\%, 5.89\%, and 2.93\% respectively. With 32 experts retained, mean accuracy reaches 62.87\%, with gains of 8.62\%, 3.79\% and 1.52\% over the same baselines. These comparisons use each pruning method's own training budget. Under the same pruning mask, number of recovery updates, and joint router training policy, our method gains 0.89\% and 1.33\% over direct-bias training, 2.72\% and 2.40\% over the parameter-matched classical shared readout, and 11.43\% and 1.00\% over random equal-size grouping at the two pruning levels, respectively. On Moonlight-16B-A3B-Instruct, the complete method reaches Avg6 values of 53.03\% and 58.86\% at $K=24$ and $K=32$, exceeding the best baseline at each level by 6.45\% and 3.56\%. These results demonstrate the performance advantage of our method over prior pruning recovery methods.

For GLM-4.7-Flash on a single A100 80GB, packing the weights of 24 or 32 retained experts per layer reduces peak GPU memory from 64.47 GiB for the unpruned model to 31.77 and 38.24 GiB, reductions of 50.7\% and 40.7\%, respectively. With 16 concurrent requests, each taking 512 input tokens and generating 128 tokens, median end-to-end output throughput rises from 658.31 tokens/s for the unpruned model to 964.36 and 902.40 tokens/s, gains of 46.5\% and 37.1\%, respectively.

Two limitations concern the recovery data and the range of models evaluated. Recovery training used only 2,048 text blocks from the C4 pretraining corpus, with the same blocks seen in both epochs. The limited amount and variety of text may restrict how well the learned biases generalize across tasks and may partly explain the remaining performance gap between the compressed and original models. Our model evaluation covers GLM-4.7-Flash and Moonlight-16B-A3B-Instruct, both with 64 routed experts per MoE layer. Future work will expand the size and variety of the recovery corpus and evaluate the method on MoE language models of different sizes and with different expert configurations.

\begingroup\small
\bibliographystyle{plainnat}
\bibliography{references}
\endgroup

\clearpage
\appendix
\section{Classical Shadows for Weighted Pauli Measurement}
\label{app:pauli-shadows}

This appendix gives a self-contained derivation of the Pauli-string sample bound for the shared readout in Section~\ref{sec:observable}. The measurement protocol and median-of-means principle follow the classical-shadow framework of Huang, Kueng, and Preskill~\citep{huang2020shadows}. We state only the special case needed for our fixed observable bank.

\paragraph{Measurement record and shadow snapshot.}
Let $\rho$ be any $n$-qubit state. For each independent copy of $\rho$, choose a basis $B_i\in\{X,Y,Z\}$ uniformly and independently for every qubit $i$, measure in those bases, and record the outcomes $s_i\in\{-1,+1\}$. Denote by $|\beta_i\rangle$ the measured eigenstate of $B_i$ with eigenvalue $s_i$. The classical-shadow snapshot for this shot is
\begin{equation}
 \widehat\rho=\bigotimes_{i=1}^{n}
       \bigl(3|\beta_i\rangle\langle\beta_i|-I\bigr).
 \label{eq:shadow-snapshot}
\end{equation}
The snapshot is a classical object computed from the recorded bases and outcomes. To see the inverse-channel intuition, the average one-qubit measurement channel maps an operator $A$ to $\mathcal M_1(A)=(A+\operatorname{Tr}(A)I)/3$; its inverse maps a rank-one measurement projector to $3|\beta_i\rangle\langle\beta_i|-I$. Tensoring this inverse across qubits gives $\mathbb E[\widehat\rho]=\rho$, including when $\rho$ is entangled. For Pauli targets, the expectation can be evaluated directly from the compact measurement record without constructing the full matrix in Eq.~\eqref{eq:shadow-snapshot}.

\paragraph{A single Pauli string.}
Write a target string as $P=\bigotimes_{i=1}^{n}P_i$, where $P_i\in\{I,X,Y,Z\}$, and let $S(P)=\{i:P_i\ne I\}$ and $k=|S(P)|$. Its single-shot estimator is
\begin{equation}
 X_P=\operatorname{Tr}(P\widehat\rho)
 =3^k\,\mathbf 1\!\left\{B_i=P_i\ \text{for all }i\in S(P)\right\}
       \prod_{i\in S(P)}s_i.
 \label{eq:shadow-single-shot}
\end{equation}
The random bases match the support of $P$ with probability $3^{-k}$. Conditioned on a match, the product of outcomes has mean $\operatorname{Tr}(P\rho)$. Consequently,
\begin{equation}
 \mathbb E[X_P]=\operatorname{Tr}(P\rho),\qquad
 \mathbb E[X_P^2]=3^{2k}3^{-k}=3^k,\qquad
 \operatorname{Var}(X_P)\leq 3^k.
 \label{eq:shadow-moments}
\end{equation}
The same shot defines $X_P$ for every preselected string $P$, and Eq.~\eqref{eq:shadow-moments} applies to each of them.

\paragraph{Simultaneous-estimation theorem.}
Let $\mathcal P=\{P_1,\ldots,P_M\}$ be a fixed set of $M\geq1$ Pauli strings, each with weight at most $w$. Let $0<\delta<1$ and $\eta>0$. Take $N=mB$ independent local-Pauli shadow shots, partition them into $B$ disjoint blocks of $m$ shots, and compute the mean $Y_{j,b}$ of the estimators $X_{P_j}$ in each block $b$. Define $\widehat r_j$ as a median of $Y_{j,1},\ldots,Y_{j,B}$. If
\begin{equation}
 m\geq\frac{4\,3^w}{\eta^2},\qquad
 B\geq 8\log\!\left(\frac{M}{\delta}\right),
 \label{eq:shadow-block-sizes}
\end{equation}
with integer block sizes rounded upward, then
\begin{equation}
 \Pr\!\left(
   \max_{1\leq j\leq M}
   \bigl|\widehat r_j-\operatorname{Tr}(P_j\rho)\bigr|\geq\eta
 \right)\leq\delta.
 \label{eq:shadow-theorem}
\end{equation}
Thus $N=O\bigl(3^w\log(M/\delta)/\eta^2\bigr)$ copies suffice to estimate the entire Pauli bank simultaneously.

\paragraph{Proof.}
For any target $P_j$, Eq.~\eqref{eq:shadow-moments} and independence of shots give
\begin{equation}
 \operatorname{Var}(Y_{j,b})
 =\frac{\operatorname{Var}(X_{P_j})}{m}
 \leq\frac{3^w}{m}.
\end{equation}
By Chebyshev's inequality and the choice of $m$ in Eq.~\eqref{eq:shadow-block-sizes}, each block estimate deviates from $r_j=\operatorname{Tr}(P_j\rho)$ by at least $\eta$ with probability at most $1/4$. The blocks use disjoint state preparations, so their error indicators are independent. The median can deviate by at least $\eta$ only if at least half the blocks are erroneous. Hoeffding's inequality for these indicators yields
\begin{equation}
 \Pr\bigl(|\widehat r_j-r_j|\geq\eta\bigr)
 \leq \exp(-B/8)\leq\delta/M.
\end{equation}
A union bound over the $M$ strings gives Eq.~\eqref{eq:shadow-theorem}. This proof explains both factors in the sample count: $3^w$ bounds the single-shot variance, while $\log(M/\delta)$ supplies high confidence for all bank entries at once.\hfill$\square$

\paragraph{Connection to expert-conditioned readouts.}
For the learned observable in Eq.~\eqref{eq:obs-readout}, the estimated expert readout is
\[
 \widehat q_{l,e,k}=\sum_j A_{l,e,k,j}\widehat r_{l,j}.
\]
On the event in Eq.~\eqref{eq:shadow-theorem},
\begin{equation}
 |\widehat q_{l,e,k}-q_{l,e,k}|
 \leq\eta\sum_j|A_{l,e,k,j}|
 =\eta\|A_{l,e,k,:}\|_1.
\end{equation}
If the coefficient rows under consideration satisfy $\|A_{l,e,k,:}\|_1\leq\Lambda$, setting $\eta=\epsilon/\Lambda$ gives readout error at most $\epsilon$ with $O\bigl(3^w\Lambda^2\log(M/\delta)/\epsilon^2\bigr)$ shots. The simultaneous bank event applies to every expert and channel formed from that bank.

\clearpage
\section{Detailed serving measurements}
\label{app:serving-detail}

Table~\ref{tab:serving-detail} gives the median of three timed runs for each workload on one A100 80GB. Base is the unpruned GLM-4.7-Flash model; Direct and PQC denote direct-bias and observable-encoded grouped-PQC recovery with joint router updates. K32 and K24 retain 32 and 24 experts per MoE layer. Input/output gives tokens per request; Conc. is concurrent requests. TTFT is mean time to first token per request (ms); TPOT is mean time per subsequent output token (ms/token). Decode is output throughput within the request-event decode window, Output is end-to-end output throughput, and Total counts input plus output tokens in end-to-end throughput (all in tokens/s). End-to-end metrics include prefill and decode. Each workload was warmed up once before the three timed runs. Sampled whole-card peak memory was 64.47 GiB for Base, 38.24 GiB for both K32 configurations, and 31.77 GiB for both K24 configurations.

\begingroup
\footnotesize
\setlength{\tabcolsep}{3pt}
\renewcommand{\arraystretch}{1.08}
\begin{longtable}{@{}ll l rrrrr@{}}
\caption{Full GLM-4.7-Flash serving latency and throughput across input/output lengths and concurrencies. Latencies are in ms and ms/token; throughputs are in tokens/s.}\label{tab:serving-detail}\\
\toprule
Input/output & Conc. & Model & TTFT & TPOT & Decode & Output & Total \\
\midrule
\endfirsthead
\toprule
Input/output & Conc. & Model & TTFT & TPOT & Decode & Output & Total \\
\midrule
\endhead
\bottomrule
\endfoot
512/128 & 1 & Base & 51.20 & 9.77 & 102.35 & 98.98 & 494.91 \\
512/128 & 1 & Direct K32 & 37.86 & 9.43 & 106.09 & 103.58 & 517.89 \\
512/128 & 1 & PQC K32 & 37.54 & 9.16 & 109.17 & 106.38 & 531.89 \\
512/128 & 1 & Direct K24 & 35.71 & 9.34 & 107.08 & 104.71 & 523.56 \\
512/128 & 1 & PQC K24 & 34.44 & 9.02 & 110.81 & 108.37 & 541.84 \\
\addlinespace[2pt]
512/128 & 4 & Base & 116.79 & 16.48 & 242.79 & 231.58 & 1157.91 \\
512/128 & 4 & Direct K32 & 94.23 & 13.33 & 300.06 & 286.32 & 1431.58 \\
512/128 & 4 & PQC K32 & 90.03 & 12.81 & 312.15 & 297.92 & 1489.59 \\
512/128 & 4 & Direct K24 & 90.20 & 13.01 & 307.51 & 293.73 & 1468.65 \\
512/128 & 4 & PQC K24 & 84.88 & 12.32 & 324.74 & 310.23 & 1551.15 \\
\addlinespace[2pt]
512/128 & 16 & Base & 351.18 & 21.72 & 736.64 & 658.31 & 3291.55 \\
512/128 & 16 & Direct K32 & 293.34 & 16.03 & 998.25 & 878.67 & 4393.33 \\
512/128 & 16 & PQC K32 & 275.22 & 15.69 & 1019.99 & 902.40 & 4512.02 \\
512/128 & 16 & Direct K24 & 286.45 & 15.38 & 1040.21 & 913.37 & 4566.83 \\
512/128 & 16 & PQC K24 & 262.74 & 14.64 & 1093.08 & 964.36 & 4821.81 \\
\addlinespace[2pt]
2048/256 & 1 & Base & 124.69 & 10.35 & 96.58 & 92.54 & 832.83 \\
2048/256 & 1 & Direct K32 & 102.26 & 10.00 & 99.99 & 96.50 & 868.46 \\
2048/256 & 1 & PQC K32 & 98.07 & 9.73 & 102.82 & 99.27 & 893.41 \\
2048/256 & 1 & Direct K24 & 99.36 & 9.97 & 100.32 & 96.89 & 872.01 \\
2048/256 & 1 & PQC K24 & 93.35 & 9.58 & 104.35 & 100.87 & 907.80 \\
\addlinespace[2pt]
2048/256 & 4 & Base & 382.83 & 17.00 & 235.27 & 216.92 & 1952.24 \\
2048/256 & 4 & Direct K32 & 323.25 & 13.94 & 286.87 & 263.90 & 2375.11 \\
2048/256 & 4 & PQC K32 & 304.38 & 13.56 & 295.05 & 272.12 & 2449.11 \\
2048/256 & 4 & Direct K24 & 316.01 & 13.78 & 290.17 & 267.20 & 2404.81 \\
2048/256 & 4 & PQC K24 & 289.89 & 13.06 & 306.21 & 282.79 & 2545.13 \\
\addlinespace[2pt]
2048/256 & 16 & Base & 1046.54 & 28.35 & 514.57 & 492.51 & 4432.59 \\
2048/256 & 16 & Direct K32 & 883.21 & 22.48 & 645.20 & 615.97 & 5543.76 \\
2048/256 & 16 & PQC K32 & 833.42 & 21.98 & 661.55 & 632.68 & 5694.10 \\
2048/256 & 16 & Direct K24 & 863.34 & 21.72 & 666.90 & 636.31 & 5726.76 \\
2048/256 & 16 & PQC K24 & 794.78 & 20.72 & 701.32 & 670.26 & 6032.31 \\
\addlinespace[2pt]
4096/512 & 1 & Base & 233.90 & 11.13 & 89.85 & 86.45 & 778.01 \\
4096/512 & 1 & Direct K32 & 198.54 & 10.78 & 92.76 & 89.70 & 807.32 \\
4096/512 & 1 & PQC K32 & 189.52 & 10.54 & 94.91 & 91.84 & 826.58 \\
4096/512 & 1 & Direct K24 & 194.11 & 10.73 & 93.22 & 90.20 & 811.76 \\
4096/512 & 1 & PQC K24 & 180.83 & 10.31 & 96.99 & 93.94 & 845.45 \\
\addlinespace[2pt]
4096/512 & 4 & Base & 658.79 & 18.49 & 210.78 & 202.23 & 1820.06 \\
4096/512 & 4 & Direct K32 & 564.08 & 15.64 & 249.13 & 238.96 & 2150.60 \\
4096/512 & 4 & PQC K32 & 536.89 & 15.29 & 255.01 & 244.87 & 2203.86 \\
4096/512 & 4 & Direct K24 & 553.83 & 15.49 & 251.60 & 241.42 & 2172.75 \\
4096/512 & 4 & PQC K24 & 513.23 & 14.73 & 264.70 & 254.26 & 2288.36 \\
\addlinespace[2pt]
4096/512 & 16 & Base & 2228.52 & 30.76 & 464.54 & 454.34 & 4089.04 \\
4096/512 & 16 & Direct K32 & 1920.80 & 26.41 & 540.66 & 528.87 & 4759.87 \\
4096/512 & 16 & PQC K32 & 1837.75 & 26.18 & 547.49 & 535.98 & 4823.79 \\
4096/512 & 16 & Direct K24 & 1886.26 & 25.75 & 554.02 & 541.82 & 4876.36 \\
4096/512 & 16 & PQC K24 & 1760.81 & 24.67 & 579.83 & 567.43 & 5106.90 \\
\end{longtable}
\endgroup

\end{document}